\documentclass[preprint,12pt]{elsarticle}
\usepackage{amssymb}
\usepackage{amsmath}
\usepackage{booktabs}
\usepackage{tabularx}
\usepackage{float}
\usepackage{url}

\begin{document}
\begin{frontmatter}

\title{MicroGlue: Local Feature Matching and Translation Estimation for Stitching Materials Micrographs}

\author[ad1]{Zhiming Wu}
\author[ad1]{Boyuan Ma \corref{MBY}}

\address[ad1]{University of Science and Technology Beijing, Beijing, 10083, China.}
\cortext[MBY]{corresponding author: mbytony@ustb.edu.cn.}

\begin{abstract}
The imaging system limits the field of view of materials micrographs. Stitching neighboring tiles into a wide-field image shows how microstructural features are distributed across a larger area. The stitched image also provides continuous image data for subsequent three-dimensional reconstruction and quantitative microstructural characterization.
General-purpose matchers are not adapted to the characteristics of materials micrographs or to tile pairs related primarily by translation. Repetitive textures, weak textures, and photometric differences can lead to incorrect local matches and thus to misaligned tiles.
To address this problem, we propose MicroGlue, which combines SuperPoint feature extraction, a LightGlue matcher fine-tuned with supervision, and a displacement-binning procedure to estimate the relative translation between neighboring tiles.
We construct image pairs related by translation from general-purpose COCO images and materials micrographs, then augment the training data using \emph{dark} to introduce photometric degradation and \emph{micro} to simulate vignetting in microscopy.
We estimate relative translation by binning candidate displacements.
On a test set of 600 independently acquired pairs of real materials microscopy tiles, MicroGlue improves SR@8 and SR@13 by 31.17 and 31.33 percentage points, respectively, over the original SuperPoint + LightGlue baseline.
These results show that MicroGlue outperforms the baseline in translation registration of materials micrographs and provides a viable approach for wide-field microscopy stitching and subsequent analysis.
\end{abstract}

\begin{keyword}
Materials micrographs \sep Image stitching \sep Local feature matching \sep Supervised fine-tuning
\end{keyword}

\end{frontmatter}

\section{Introduction}

Materials micrographs are essential for observing features such as grains, phase regions, and defects and for analyzing their spatial distribution within a specimen\cite{jiang2026matimageagent}.
High-magnification imaging resolves fine microstructural features, but the limited field of view makes it difficult to capture high-resolution information over a large area in a single acquisition.
A common approach is therefore to acquire overlapping tiles in sequence and stitch them into a wide-field image\cite{ma2019fast}. The resulting image reveals the distribution of microstructural features over a larger area and supports subsequent analyses such as three-dimensional reconstruction\cite{tewari2000application} and quantitative microstructural characterization\cite{zhu2024multimodal}.

Wide-field image stitching first requires determining the relative positions of neighboring tiles, often by establishing point correspondences and then estimating the translation\cite{mohammadi2024fast}.
In materials microscopy, however, an algorithm may fail to find enough reliable correspondences in the overlap or may estimate an incorrect translation from false matches.
In the first case, the algorithm produces no valid prediction. In the second, incorrect stitching misaligns microstructural features in the composite image.

These difficulties arise from the texture and imaging conditions of materials micrographs.
Materials micrographs often contain repetitive and weakly textured regions. Repetitive textures make local structures at different locations look similar, causing false matches and erroneous translation estimates. Weakly textured regions have little variation in intensity, yielding fewer detected keypoints and potentially too few correspondences for translation estimation.
Imaging conditions can also cause substantial differences in brightness and contrast between corresponding regions of neighboring tiles, making it more difficult to establish point correspondences.

Conventional methods for stitching materials micrographs commonly estimate displacements by phase correlation\cite{chalfoun2017mist} or extract features with methods such as SIFT\cite{lowe2004distinctive} and ORB\cite{rublee2011orb} and establish correspondences by comparing descriptors.
Learning-based methods can use relationships among features within and across images to infer local correspondences.
Deep learning has already been applied to microscopy stitching. Deep \(\mu\)Stitch performs global stitching of optical micrographs\cite{wang2025deep}, DEMIS\cite{bioimaging25} uses LoFTR to match electron microscopy tiles, and SuperPoint\cite{DeTone_2018_CVPR_Workshops} has been paired with the local feature matcher LightGlue\cite{Lindenberger_2023_ICCV} for tile registration\cite{mohammadi2024comparative}.
This study addresses translation registration of materials microscopy tiles, focusing on the difficulty of finding reliable correspondences in the presence of repetitive textures, weak textures, and photometric differences.

We propose MicroGlue, which combines SuperPoint feature extraction, a LightGlue matcher fine-tuned with supervision, and displacement binning for translation estimation.
For training, we construct image pairs with known translations from general-purpose COCO images and materials micrographs. We apply two photometric augmentations, \emph{dark} and \emph{micro}, and fine-tune only the first five Transformer layers of LightGlue while keeping SuperPoint fixed.
At inference, we use the output matches to generate candidate displacements and estimate the relative translation as the component-wise median of the displacements in the most populated bin.
We evaluate MicroGlue on 600 pairs of real materials microscopy tiles, using SuperPoint with the original LightGlue as the direct baseline and applying the same translation estimation rule to both methods. MicroGlue improves the registration success rates at tolerances of 8 and 13 pixels by 31.17 and 31.33 percentage points, respectively, over the baseline, and increases the mean number of correct matches from 13.94 to 21.16.

\begin{figure}[htbp]
\centering
\includegraphics[width=\linewidth]{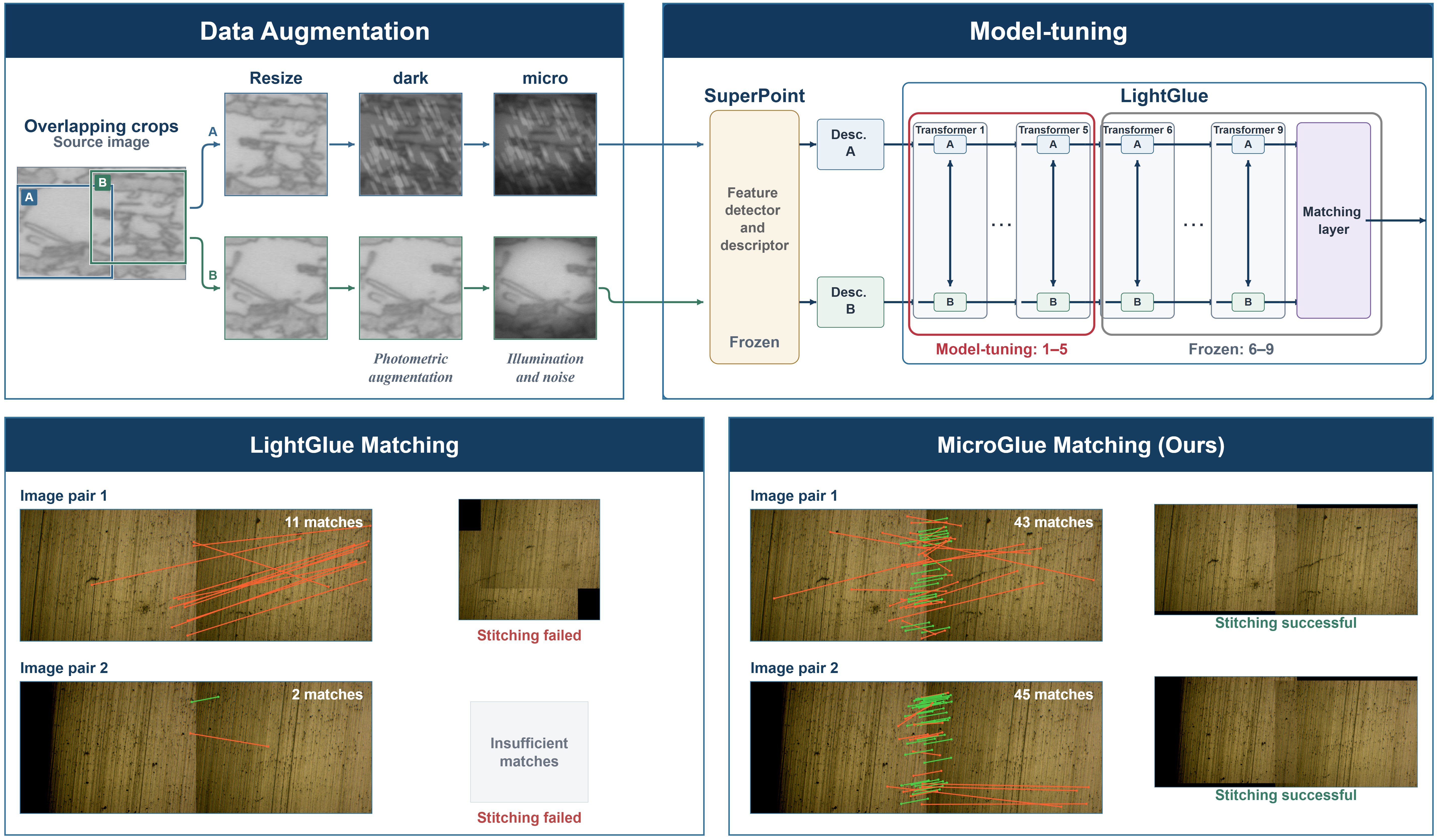}
\caption{Overview of the MicroGlue workflow and examples of matching and stitching results.}
\label{fig:microglue-overview}
\end{figure}

The main contributions are as follows.

(1) \textbf{Application.} We adapt learning-based local feature matching to register overlapping neighboring materials microscopy tiles at the same scale for wide-field stitching.

(2) \textbf{Method.} We propose MicroGlue, which generates training pairs with known translations by cropping a common source image, uses two photometric augmentations for supervised fine-tuning of LightGlue, and estimates relative translation from the matches by two-dimensional displacement binning.

(3) \textbf{Experimental validation.} We compare MicroGlue with six baselines on a test set of 600 independently acquired pairs of real materials microscopy tiles.
MicroGlue achieves SR@8 and SR@13 of 70.33\% and 70.50\%, respectively, improving over the direct baseline by 31.17 and 31.33 percentage points. The mean number of correct matches increases from 13.94 to 21.16.

The MicroGlue code, trained model weights, and test set are publicly available (see Data availability).

The rest of the article is organized as follows. Section 2 reviews microscopy image stitching and local feature matching. Section 3 describes training data generation, model fine-tuning, and translation estimation. Section 4 presents the experimental setup and results, Section 5 discusses the method's applicability and limitations, and Section 6 concludes the paper.

\section{Related Work}

Microscopy image stitching typically consists of registering neighboring tiles, determining their global positions, and blending the images.
The first step identifies neighboring tiles from their image content and estimates the relative transformations between them.
Multiple relative transformations are then combined to determine tile positions in a common coordinate system and reduce the accumulation of pairwise stitching errors.
Finally, the overlapping regions are blended to produce a wide-field image\cite{preibisch2009globally}.
Registration of neighboring tiles provides the geometric relationships needed to determine the overall layout. This study focuses on registration when translation is the predominant transformation.

One class of methods registers neighboring tiles by estimating displacements directly from pixel intensities or frequency-domain information.
For example, MIST combines phase correlation with constraints from a microscope stage model to estimate tile positions, whereas ASHLAR\cite{muhlich2022stitching} uses subpixel phase correlation for tile alignment and registration across imaging rounds.
For acquisitions without tile overlap, other work combines acquisition geometry, aberration correction, and intensity compensation to address discrepancies at tile boundaries\cite{chen2026zero}.
Another class of methods establishes local feature correspondences in overlapping regions and estimates geometric transformations from the corresponding points.
The following subsections describe how conventional and learning-based methods establish these correspondences.

\subsection{Conventional Feature Matching}

Conventional local feature matching generally comprises keypoint detection, descriptor construction, and descriptor matching.
For example, SIFT detects keypoints in scale space and describes their neighborhoods using local gradient statistics.
SURF accelerates feature computation using integral images\cite{bay2008speeded}.
ORB combines orientation-aware FAST keypoints with rotated BRIEF binary descriptors and compares candidate matches using Hamming distance.
Descriptors are matched by brute-force search or approximate nearest-neighbor search with a method such as FLANN. A nearest-neighbor distance ratio test rejects ambiguous candidates\cite{muja2009fast}.
Methods such as RANSAC can then reject candidate correspondences that are geometrically inconsistent\cite{fischler1981random}.

For microscopy stitching, Ma et al. used incremental search to accelerate sequential stitching of materials micrographs.
Mohammadi et al. examined the difficulties that repetitive and low-information regions pose for microscopy tile stitching.
Zhao et al. used the amplitude and phase channels of atomic force microscopy images to provide complementary information for feature matching\cite{zhao2025bi}.

\subsection{Deep Learning for Feature Matching}

Learning-based methods use neural networks to replace conventional algorithms in feature extraction and correspondence estimation.
For feature extraction, SuperPoint jointly learns keypoints and descriptors, DISK\cite{NEURIPS2020_a42a596f} learns local features through policy gradients, ALIKED\cite{10111017} uses deformable transformations to extract keypoint descriptors, and XFeat\cite{Potje_2024_CVPR} uses a feature extractor designed for lightweight image matching.
For correspondence estimation, SuperGlue\cite{Sarlin_2020_CVPR} uses contextual information within and across images to infer sparse matches.
LightGlue builds on SuperGlue's attention-based matching approach and adapts its computational depth and the number of keypoints used for matching to the difficulty of the image pair.

Beyond sparse matching based on detected keypoints, LoFTR\cite{Sun_2021_CVPR} and Efficient LoFTR\cite{wang2024efficient} establish semi-dense correspondences directly on feature maps, while RoMa\cite{Edstedt_2024_CVPR} combines pretrained and fine-grained features to estimate dense correspondences.
To address appearance differences across imaging modalities, MINIMA\cite{Ren_2025_CVPR} improves matching by expanding the cross-modal training data, while Patch Your Matcher\cite{frolov2026patch} uses correspondence-preserving image translation to make use of existing single-modality matchers.
These studies indicate that the applicability of matching models depends on the distribution of training images and the supervision used for correspondences. They also suggest ways to adapt training to specific imaging tasks.

Learning-based methods have also been used in microscopy stitching.
Deep \(\mu\)Stitch uses an unsupervised sliding-window framework for global microscopy image stitching. DEMIS uses LoFTR to match electron microscopy tiles and then jointly optimizes their translation and rotation parameters.

Repetitive textures and weak textures remain challenges in registering materials microscopy tiles.
Repetitive textures produce similar-looking candidates at multiple locations, whereas weak textures reduce the number of reliable correspondences available for translation estimation.
This study examines how to improve the reliability of learned correspondences and obtain stable relative displacement estimates for neighboring materials microscopy tiles related primarily by translation, despite these texture conditions and photometric differences between tiles.

\section{Method}

\begin{figure}[htbp]
\centering
\includegraphics[width=\linewidth]{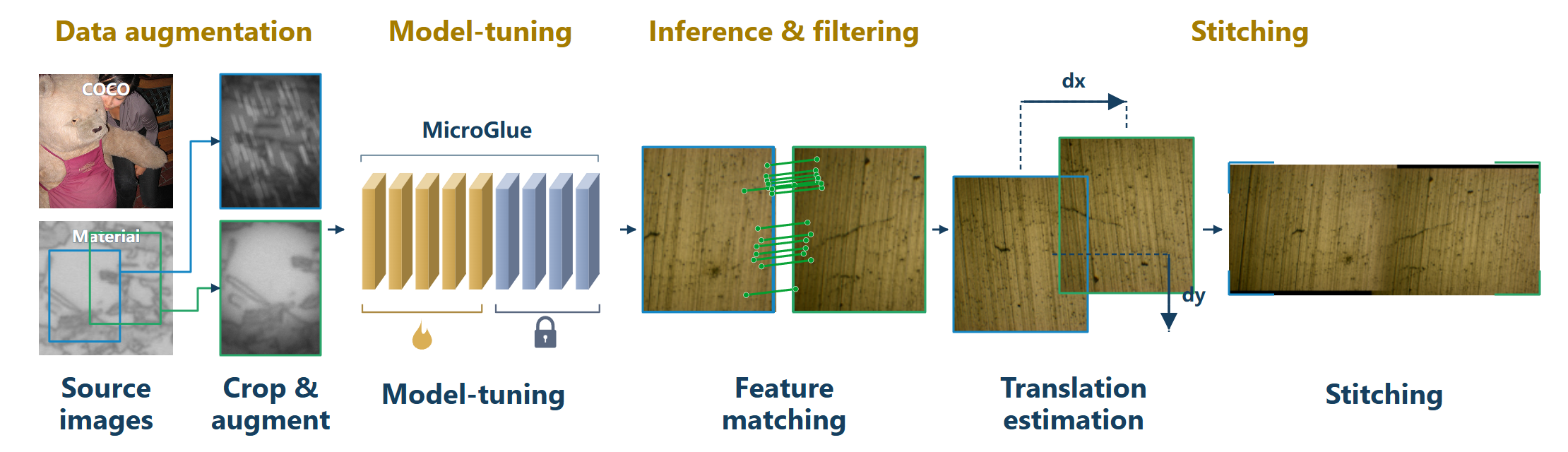}
\caption{Overview of the MicroGlue workflow. The groups of network layers represent the nine Transformer layers in the matcher.}
\label{fig:finetuning-framework}
\end{figure}

MicroGlue combines feature extraction, feature matching, and translation estimation. It takes two neighboring tiles as input and outputs their relative translation.
We use image pairs related by pure translation to fine-tune the matcher with supervision. Fig.~\ref{fig:finetuning-framework} shows the overall workflow.

\subsection{Data Generation}

We crop two overlapping patches of size \(w \times h\) from the same source image and denote them by \(A\) and \(B\). Their coordinates in the source image are \(\mathbf{O}_{A} = (x_{A},y_{A})\) and \(\mathbf{O}_{B} = (x_{B},y_{B})\), respectively.
The stitching offset of image \(B\) relative to image \(A\) is defined as

\begin{equation}
\mathbf d_{\mathrm{gt}} = \mathbf{O}_{B} - \mathbf{O}_{A}.
\end{equation}

The local coordinates of a corresponding point in the two images satisfy

\begin{equation}
\mathbf{P}_{B}=\mathbf{P}_{A}-\mathbf d_{\mathrm{gt}}.
\end{equation}

Cropping and geometric transformations have also been used to augment EBSD microstructure images for deep learning\cite{han2024inverse}.
Cropping from the same source image simulates the partial overlap of neighboring fields of view in materials microscopy. The crop coordinates directly determine the ground-truth translation.

We apply the \emph{dark} and \emph{micro} photometric augmentations in sequence to simulate photometric differences between neighboring materials microscopy tiles and improve the model's robustness to changes in imaging conditions.

\noindent The \emph{dark} augmentation uses Albumentations\cite{buslaev2020albumentations} to apply random photometric and degradation transforms. The following operations are applied in sequence to each image, with independent probabilities: rain droplets (\(p = 0.2\)), brightness and contrast adjustments (\(p = 0.5\)), a degradation group comprising blur, motion blur, ISO noise, and compression (\(p = 0.1\)), gamma adjustment (\(p = 0.1\)), and a color transform group comprising histogram equalization, CLAHE, grayscale conversion, sepia, and HSV transforms (\(p = 0.5\)).

The brightness and contrast transform is given by

\begin{equation}
I_{\text{bc}}\left( x \right) = clip(\alpha I\left( x \right) + \beta I_{\max},0,I_{\max}),
\end{equation}

\noindent Here, \(\alpha \sim \mathcal{U}\left( 0.7,1.0 \right)\) is the contrast scaling factor, and \(\beta \sim \mathcal{U}\left( - 0.4,0 \right)\) specifies the brightness offset as a fraction of the maximum pixel intensity.

The gamma transform is given by

\begin{equation}
I_{\gamma}\left( x \right) = I_{\max}\left( \frac{I\left( x \right)}{I_{\max}} \right)^{\gamma},\ \ \gamma \sim \mathcal{U}\left( 0.15,0.65 \right).
\end{equation}

The \emph{micro} augmentation simulates vignetting in microscopy images, where the center is brighter than the edges\cite{peng2017basic}, and adds imaging noise.
Let \(\left( x,y \right)\) denote the pixel coordinates, \(\left( c_{x},c_{y} \right)\) the illumination center, and \(D\) half the image diagonal. The normalized distance from a pixel to the illumination center is defined as

\begin{equation}
\rho\left( x,y \right) = \frac{\sqrt{\left( x - c_{x} \right)^{2} + \left( \left( y - c_{y} \right)\text{/}e \right)^{2}}}{D}.
\end{equation}

\noindent Here, \(e\) is the ellipticity.
The illumination attenuation field is defined as

\begin{align}
F\left( x,y \right) &= 1 - \exp\left\lbrack - \left( \frac{\rho\left( x,y \right)}{r} \right)^{k} \right\rbrack,\\
L\left( x,y \right) &= 1 - s\,\frac{F\left( x,y \right)}{F_{\max}}.
\end{align}

\noindent Here, \(F_{\max}\) is the maximum value of \(F\) over the current image for the chosen parameters, and \(s\), \(r\), and \(k\) are the illumination parameters.
The default parameter ranges are \(s \in \left\lbrack 0.60,0.65 \right\rbrack\), \(r \in \left\lbrack 0.68,0.72 \right\rbrack\), and \(k \in \left\lbrack 4,5 \right\rbrack\). The base illumination center is randomly offset near the image center.

\begin{equation}
J\left( x,y \right) = I\left( x,y \right)L\left( x,y \right).
\end{equation}

After applying nonuniform illumination, we normalize the image intensity \(J\left( x,y \right)\) to \(\lbrack 0,\ 1\rbrack\) and add Poisson shot noise and Gaussian read noise as follows:

\begin{align}
K\left( x,y \right) &\sim \text{Poisson}\left( nJ\left( x,y \right) \right),\\
\epsilon\left( x,y \right) &\sim \mathcal{N}\left( 0,\sigma_{r}^{2} \right).
\end{align}

\begin{equation}
I_{\text{micro}}\left( x,y \right) = clip\left( \frac{K\left( x,y \right)}{n} + \epsilon\left( x,y \right),\ 0,\ 1 \right).
\end{equation}

\noindent Here, \(n \in \left\lbrack 5000,20000 \right\rbrack\) is the effective photon-count parameter. The standard deviation of the read noise is sampled from \(\sigma_{r} \sim \mathcal{U}\left( 0.5/255,1.5/255 \right)\), corresponding to 0.5 to 1.5 gray levels in an 8-bit image.
The Poisson and Gaussian terms model intensity-dependent shot noise and read noise, respectively\cite{foi2008practical}. This type of noise model has been used in microscopy imaging studies\cite{zhang2019fluorescence}.

The \emph{dark} augmentation is sampled separately for each image, so the two images undergo different types and degrees of degradation.
For \emph{micro}, each image pair shares a set of base illumination parameters, with a small illumination-center offset and independently sampled noise applied to each image. This produces similar but distinct imaging conditions within a pair.

\subsection{Model Architecture}

\begin{figure}[H]
\centering
\includegraphics[width=\linewidth]{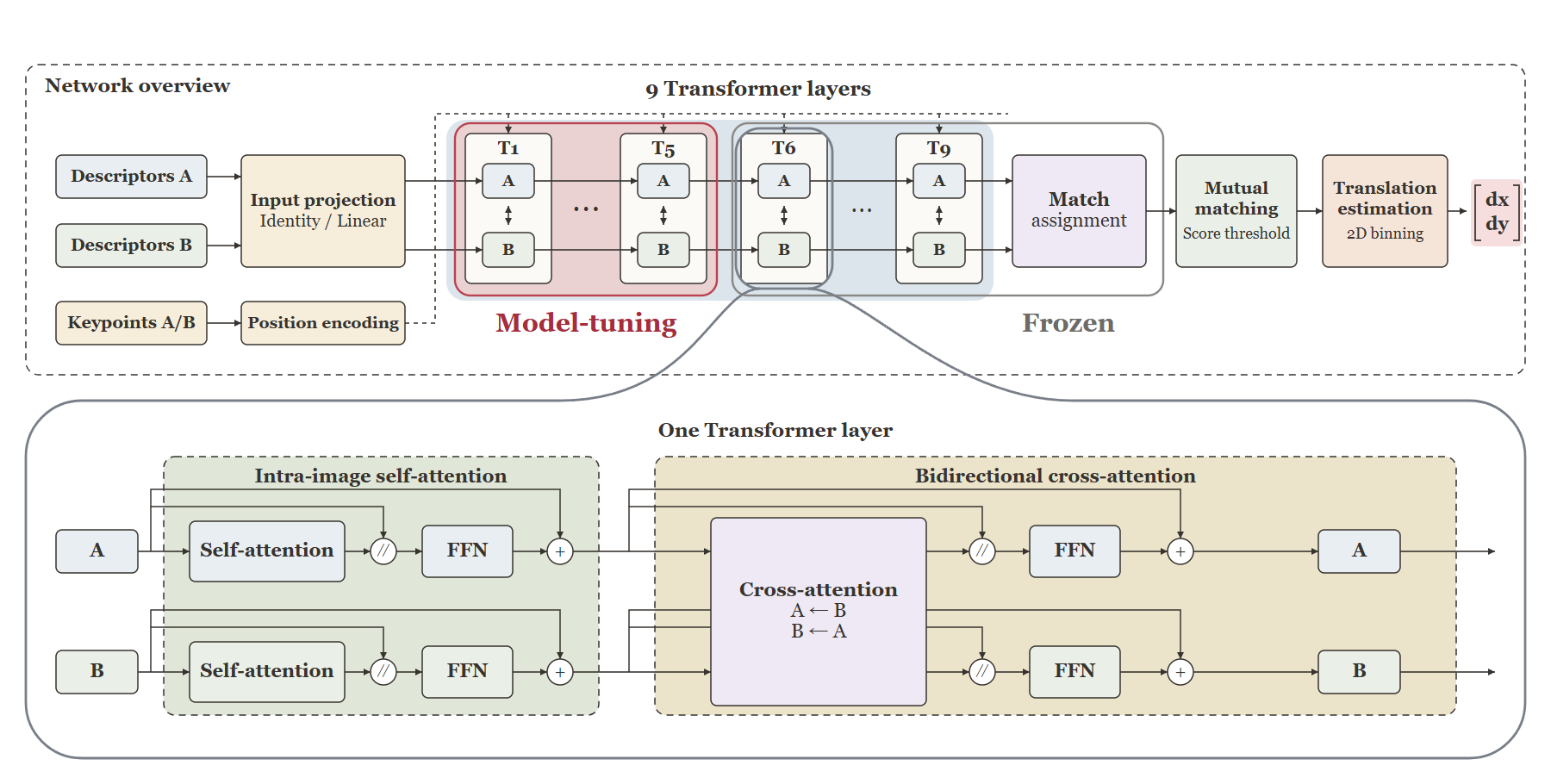}
\caption{LightGlue architecture of the MicroGlue matcher and the parameters updated during fine-tuning}
\label{fig:lightglue-architecture}
\end{figure}

MicroGlue consists of three modules. The feature extractor uses SuperPoint and its existing weights to extract keypoints and descriptors from both images. The matcher retains the LightGlue architecture and is fine-tuned from its initial weights, as shown in Fig.~\ref{fig:lightglue-architecture}. It uses self-attention and cross-attention to establish point correspondences. The translation estimator bins the displacements from the retained correspondences in two dimensions and takes the component-wise median in the most populated bin to obtain the relative translation:

\begin{equation}
\widehat{\mathbf d}=(\widehat d_x,\widehat d_y).
\end{equation}

\noindent Here, \(\widehat d_x\) is the horizontal displacement along the image \(x\)-axis, and \(\widehat d_y\) is the vertical displacement along the image \(y\)-axis.
Section~\ref{sec:translation-estimation} describes the estimation procedure in detail.

%Fig.~\ref{fig:lightglue-architecture} shows the matcher architecture and indicates which parameters are updated.

\subsection{Fine-Tuning Strategy}

We use the COCO dataset and materials micrographs to construct training pairs related by pure translation, as described in Section~3.1.
During training, we keep SuperPoint fixed and use the ground-truth translations from cropping to supervise keypoint correspondences.
We initialize the matcher with pretrained LightGlue weights and retain its original loss function. We update only the parameters of the first five Transformer layers and freeze all remaining parameters.

\subsection{Translation Estimation}
\label{sec:translation-estimation}

Given the matched points, MicroGlue estimates the translation between neighboring tiles using two-dimensional displacement binning and a within-bin median.
Let \(\mathbf{p}_{Ak}\) and \(\mathbf{p}_{Bk}\) denote the coordinates of the \(k\)th match in the original coordinate systems of images \(A\) and \(B\), respectively.
Following the translation convention in Section~3.1, the candidate translation from this correspondence is

\begin{equation}
\mathbf{d}_{k}=\mathbf{p}_{Ak}-\mathbf{p}_{Bk}.
\end{equation}

Let \(M\) denote the number of candidate translations, indexed by \(k=1,\ldots,M\).
If \(M<3\), we return no translation prediction. Otherwise, we bin the candidate translations in two dimensions.

We set the bin width to \(b=5\) pixels and compute the integer bin coordinates for both components of each candidate translation:

\begin{equation}
\begin{aligned}
\mathbf{q}_{k}&=(q_{k,x},q_{k,y}),\\
q_{k,j}&=\left\lfloor\frac{d_{k,j}}{b}+\frac{1}{2}\right\rfloor,\qquad j\in\{x,y\}.
\end{aligned}
\end{equation}

Candidate translations with the same bin coordinates are assigned to the same bin, defined as

\begin{equation}
\mathcal{B}(\mathbf{q})=\{k\in\{1,\ldots,M\}:\mathbf{q}_{k}=\mathbf{q}\}.
\end{equation}

The final prediction is the component-wise median of the translations in the bin \(\mathcal{B}^{*}\) containing the most candidates:

\begin{equation}
\widehat{\mathbf d}=
\left(
\operatorname{median}_{k\in\mathcal{B}^{*}}d_{k,x},
\operatorname{median}_{k\in\mathcal{B}^{*}}d_{k,y}
\right).
\end{equation}

\section{Experiments and Results}

\subsection{Data Splits}

The source images comprise 250 general-purpose COCO images\cite{10.1007/978-3-319-10602-1_48} and 250 materials micrographs. We split the source images into training and validation sets at a 3:1 ratio, then use the cropping and augmentation procedure in Section~3.1 to construct datasets for supervised fine-tuning of the MicroGlue matcher.

For this study, we constructed a test set of 600 pairs of real materials microscopy tiles and determined their reference translations by manual stitching. The test images are independent of and do not overlap with the source images used for training or validation.
The test images include regions with sparse texture and regions with pronounced repetitive patterns, both of which make registration difficult. We used this test set for the main comparison and ablation studies and have made it publicly available.

\subsection{Experimental Setup}

Experiments ran on Windows~11 with an AMD Ryzen~9 9955HX processor, 32~GB of RAM, and an NVIDIA GeForce RTX 5060 Laptop GPU with 8~GB of video memory. The software environment used Python~3.10 and CUDA~12.8.
The initial weights for both SuperPoint and LightGlue were taken from the \texttt{v0.1\_arxiv} release of the official LightGlue repository.

At inference, we set the maximum input image side length to 1024~px for all methods and map the matched points back to their respective original image coordinate systems for translation estimation and error evaluation.
SuperPoint retains at most 512 keypoints.

The original LightGlue matcher and the MicroGlue matcher retain only correspondences with match scores above 0.1. ORB + BFMatcher and SIFT + FLANN apply a nearest-neighbor ratio test with a threshold of 0.75.
For all methods, we estimate translation from the resulting correspondences using the procedure in Section~\ref{sec:translation-estimation}.

Training uses the AdamW\cite{loshchilov2018decoupled} optimizer, the original LightGlue loss, and a random seed of 0. Table~\ref{tab:training-configuration} lists the training settings.

\begin{table}[htbp]
\centering
\caption{Training configuration}
\label{tab:training-configuration}
\begin{tabular}{ll}
\toprule
\textbf{Parameter} & \textbf{Setting} \\
\midrule
Base learning rate & \(1 \times 10^{- 4}\) \\
Batch size & 16 \\
Training epochs & 20 \\
Layers updated & Transformer layers 1--5 \\
\bottomrule
\end{tabular}

\end{table}

\subsection{Evaluation Metrics}
\label{sec:evaluation-metrics}

The evaluation metrics are success rate within tolerance, mean number of matches, mean number of correct matches, mean Euclidean translation error, and mean runtime per image pair.
Let \(N\) denote the number of real tile pairs in the test set and \(V\) the set of pairs with valid predictions. For pair \(i\), let \(\mathbf d_{\mathrm{gt},i}\) denote the reference translation obtained by manual stitching and \(\widehat{\mathbf d}_i\) the predicted translation.
For image pairs with a valid prediction, the Euclidean translation error is defined as

\begin{equation}
e_i=\left\|\widehat{\mathbf d}_i-\mathbf d_{\mathrm{gt},i}\right\|_2,\qquad i\in V.
\end{equation}

The mean Euclidean error (MEE) of the translation estimates is

\begin{equation}
MEE = \frac{1}{\left| V \right|}\sum_{i \in V}^{}e_{i}
\end{equation}

We measure error in pixels at the original resolution of the evaluation tiles and include all valid predictions in the mean.
Image pairs without a valid prediction are excluded from the mean error calculation.

The success rate (SR) within tolerance is the proportion of all image pairs whose translation error does not exceed a given threshold \(\tau\):

\begin{equation}
SR@\tau = \frac{\left| \left\{ i \in V : e_{i} \leq \tau \right\} \right|}{N} \times 100\%
\end{equation}

All test images have a resolution of \(1024\times1024\) pixels. We report success rates at tolerances of 8 and 13 pixels, denoted SR@8 and SR@13, respectively.
Image pairs without a valid prediction are counted as failures.

Let \(m_{i}\) and \(c_{i}\) denote the numbers of matches and correct matches for image pair \(i\), respectively. A match is correct if the Euclidean distance between its displacement and the reference translation is at most 8~px.
The mean number of matches (MM) and mean number of correct matches (MCM) are defined as

\begin{align}
MM &= \frac{1}{N}\sum_{i = 1}^{N}m_{i},\\
MCM &= \frac{1}{N}\sum_{i = 1}^{N}c_{i}
\end{align}

Both metrics are computed over all image pairs, regardless of whether the final translation prediction is valid or successful.

Runtime per pair is measured from the moment the two images are passed to the algorithm until it returns a translation prediction or determines that no valid prediction can be made.
Mean runtime (Avg. Time) is computed over all test pairs and reported in milliseconds per pair.
All result tables below use the definitions and reporting conventions in this section. MEE includes only valid predictions, whereas SR, MM, MCM, and mean runtime include all image pairs.

\subsection{Main Comparison}
\label{sec:main-comparison}

To evaluate MicroGlue on translation registration of materials micrographs, we compare methods on the test set of 600 real tile pairs described above.
The comparison includes ORB + BFMatcher, SIFT + FLANN, and four LightGlue pipelines that use SIFT, DISK, ALIKED, or SuperPoint.
All methods use the translation estimation procedure in Section~\ref{sec:translation-estimation}. We refer to the combination of SuperPoint and the original LightGlue as the original baseline.
Table~\ref{tab:main-comparison} presents the results.

\begin{table}[htbp]
\centering
\caption{Matching and translation estimation results of the different methods on the test set. Bold and underlined values indicate the best and second-best results, respectively. Upward and downward arrows indicate that higher and lower values are better, respectively.}
\label{tab:main-comparison}
\small
\setlength{\tabcolsep}{2pt}
\renewcommand{\arraystretch}{1.15}
\begin{tabularx}{\linewidth}{@{}>{\raggedright\arraybackslash}Xrrrrrrr@{}}
\toprule
Method & Year & \shortstack{SR@8\\(\%) $\uparrow$} & \shortstack{SR@13\\(\%) $\uparrow$} & MM $\uparrow$ & MCM $\uparrow$ & \shortstack{MEE (px)\\$\downarrow$} & \shortstack{Avg. Time\\(ms/pair) $\downarrow$} \\
\midrule
ORB + BFMatcher (k-NN) & 2011 & 2.00 & 2.00 & 6.39 & 0.14 & 1101.74 & \textbf{23.82} \\
SIFT + FLANN (k-NN) & 2009 & 11.17 & 11.17 & 10.13 & 0.98 & 960.14 & 214.87 \\
SIFT + LightGlue & 2023 & 18.33 & 18.33 & 17.00 & 2.88 & 817.75 & 343.39 \\
DISK + LightGlue & 2023 & 9.17 & 9.17 & 31.36 & 2.25 & 886.04 & 264.78 \\
ALIKED + LightGlue & 2023 & 28.67 & 28.67 & \underline{32.13} & 7.58 & 709.17 & \underline{146.42} \\
SuperPoint + LightGlue & 2023 & \underline{39.17} & \underline{39.17} & 17.26 & \underline{13.94} & \underline{332.24} & 160.80 \\
MicroGlue & - & \textbf{70.33} & \textbf{70.50} & \textbf{43.55} & \textbf{21.16} & \textbf{325.59} & 158.46 \\
\bottomrule
\end{tabularx}
\par\smallskip
\begin{minipage}{\linewidth}
\footnotesize
\raggedright
Note: SR@8 and SR@13 are the success rates at tolerances of 8 and 13~px, respectively. MM and MCM are the mean numbers of matches and correct matches. A match is counted as correct if its displacement error is at most 8~px. MEE is computed over valid predictions only, and all other metrics are computed over all image pairs.
BFMatcher denotes brute-force matching, and k-NN denotes \(k\)-nearest-neighbor matching.
\end{minipage}
\end{table}

The baselines achieve SR@8 values of 2.00\% to 39.17\%, reflecting the difficulty of feature matching and translation estimation in the repetitive and weakly textured regions of this test set. The original baseline achieves the highest SR@8 among the baselines and is used below to assess the effect of fine-tuning.

MicroGlue achieves SR@8 and SR@13 of 70.33\% and 70.50\%, respectively, improving over the original baseline by 31.17 and 31.33 percentage points. The mean number of matches rises from 17.26 to 43.55, and the mean number of correct matches rises from 13.94 to 21.16. These results indicate that fine-tuning the matcher produces more correct correspondences, which in turn improves the success rate within tolerance.

The MEE values of MicroGlue and the original baseline are 325.59~px and 332.24~px, respectively.
Because MEE is computed only for valid predictions and the two methods produce valid predictions for different numbers and subsets of image pairs, MEE alone is insufficient for comparing overall translation estimation accuracy.
Section~5 discusses the relationship among success rates within tolerance, match statistics, and errors.

MicroGlue performs better than the original baseline on translation registration when success rate within tolerance, the number of valid predictions, and the number of correct matches are considered together.

\begin{figure}[H]
\centering
\includegraphics[width=\linewidth,height=0.78\textheight,keepaspectratio]{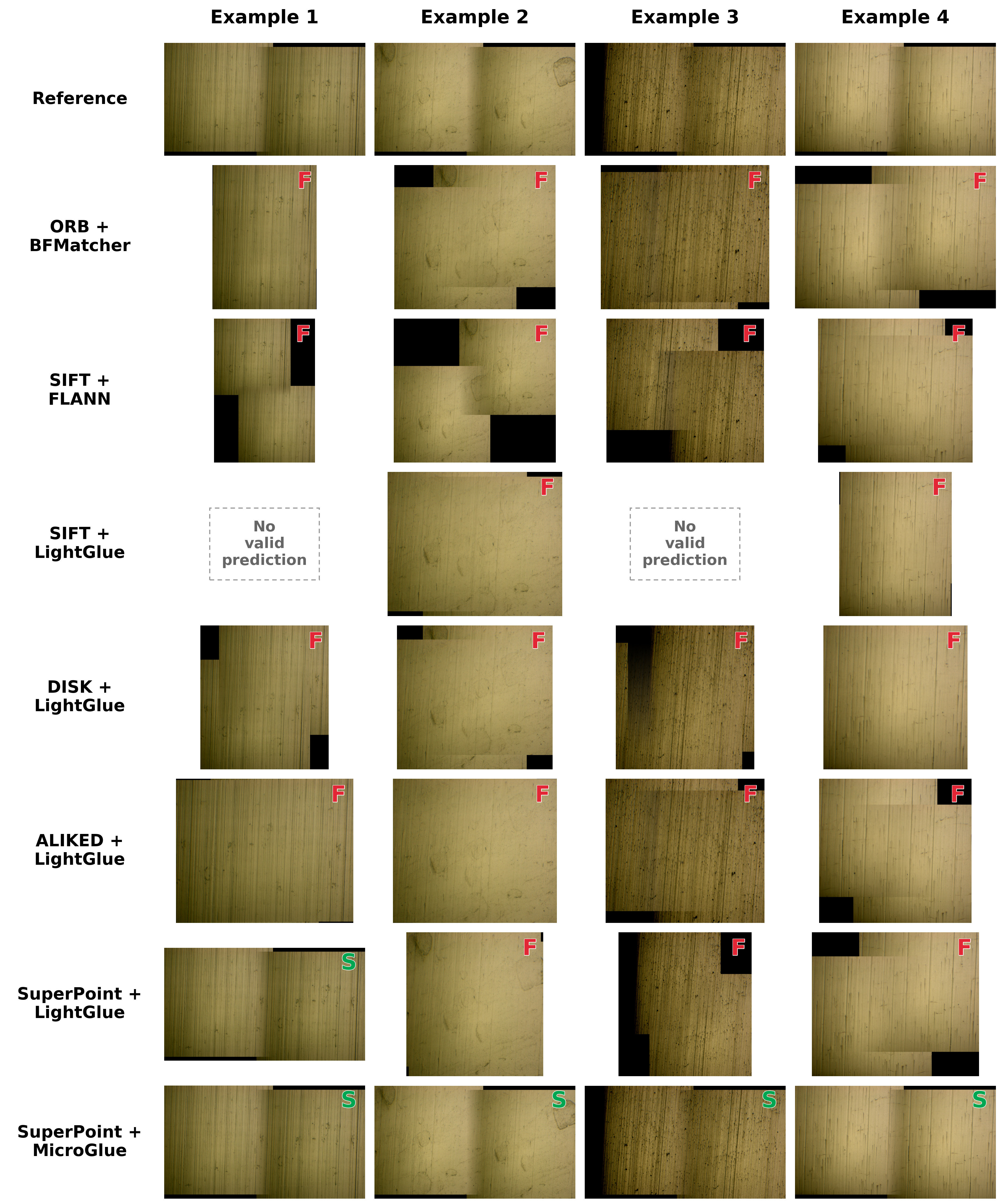}
\caption{Comparison of stitching results on materials micrographs across methods.}
\label{fig:stitching-comparison}
\begin{minipage}{\linewidth}
\footnotesize\raggedright
Note: S denotes successful registration (translation error \(\leq 8\)~px), and F denotes failure.
\end{minipage}
\end{figure}

\begin{figure}[H]
\centering
\includegraphics[width=\linewidth,height=0.78\textheight,keepaspectratio]{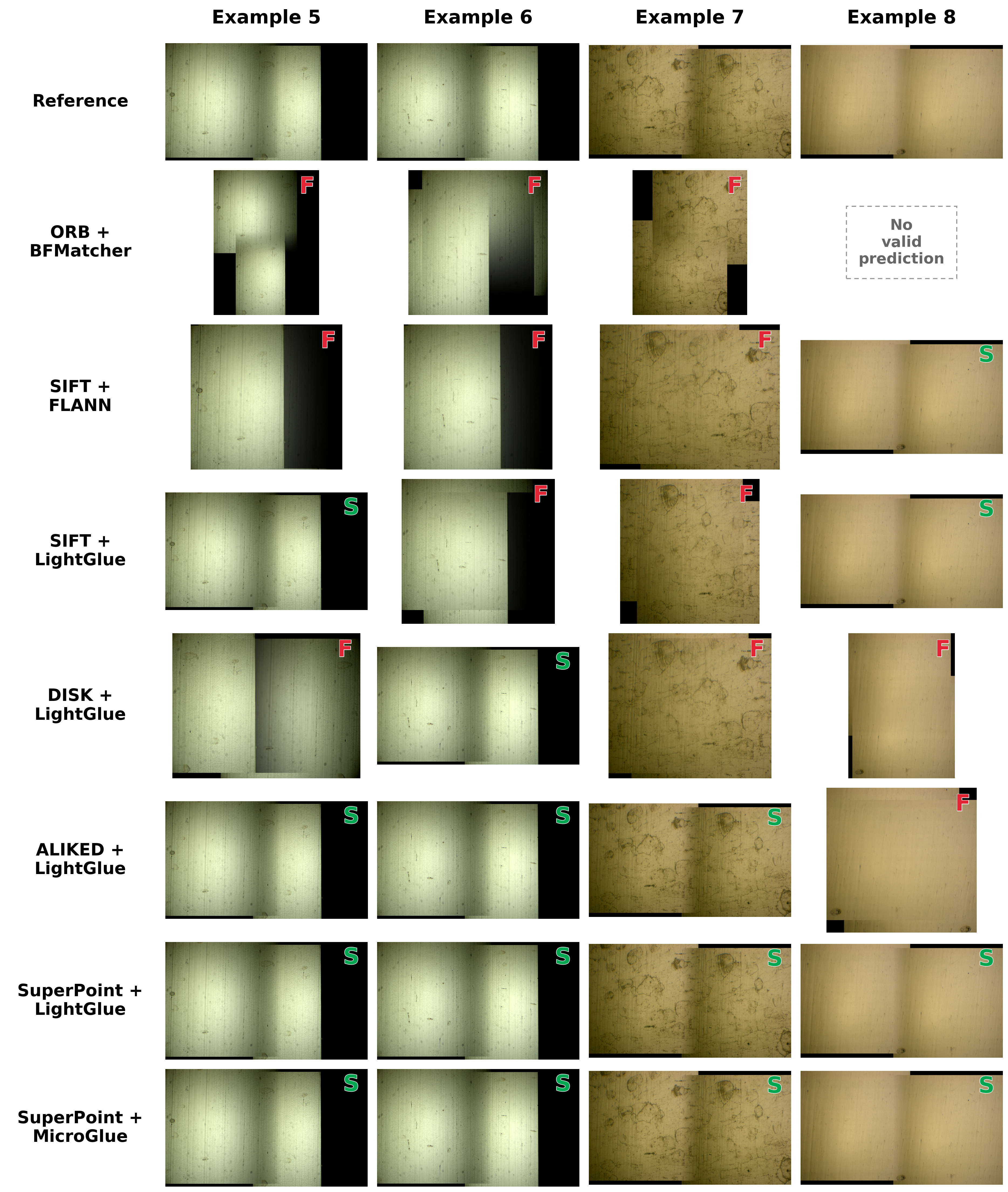}
\caption{Comparison of stitching results on materials micrographs across methods (continued)}
\label{fig:stitching-comparison-2}
\begin{minipage}{\linewidth}
\footnotesize\raggedright
Note: S denotes successful registration (translation error \(\leq 8\)~px), and F denotes failure.
\end{minipage}
\end{figure}

Figs.~\ref{fig:stitching-comparison} and~\ref{fig:stitching-comparison-2} show the stitching results of the different methods on materials micrographs.

\subsection{Ablation Studies}

To analyze how training settings affect MicroGlue, we conduct ablation studies on photometric augmentation, the number of unfrozen Transformer layers, and the source of the training data.
We evaluate all configurations on the test set of 600 tile pairs.
The full configuration uses both \emph{dark} and \emph{micro} augmentations, unfreezes the first five Transformer layers of the LightGlue matcher, and constructs training data from both COCO images and materials micrographs.
All other training and evaluation settings are held constant in each ablation.

\subsubsection{Photometric Augmentation}

To assess the effect of the two photometric augmentations, we remove \emph{dark}, \emph{micro}, or both and compare the results with those of the full configuration. Table~\ref{tab:augmentation-ablation} presents the results.

\begin{table}[htbp]
\centering
\caption{Results of the photometric augmentation ablation}
\label{tab:augmentation-ablation}
\small
\setlength{\tabcolsep}{3pt}
\renewcommand{\arraystretch}{1.15}
\begin{tabular}{@{}ccrrrrrr@{}}
\toprule
Dark & Micro & \shortstack{SR@8\\(\%) $\uparrow$} & \shortstack{SR@13\\(\%) $\uparrow$} & MM $\uparrow$ & MCM $\uparrow$ & \shortstack{MEE (px)\\$\downarrow$} & \shortstack{Avg. Time\\(ms/pair) $\downarrow$} \\
\midrule
-- & -- & 52.83 & 52.83 & 34.72 & 17.57 & 457.99 & \underline{146.65} \\
-- & $\checkmark$ & 60.83 & 60.83 & \textbf{44.50} & 17.59 & 433.07 & 150.29 \\
$\checkmark$ & -- & \underline{63.33} & \underline{63.33} & 33.00 & \underline{19.92} & \underline{395.51} & \textbf{144.09} \\
$\checkmark$ & $\checkmark$ & \textbf{70.33} & \textbf{70.50} & \underline{43.55} & \textbf{21.16} & \textbf{325.59} & 158.46 \\
\bottomrule
\end{tabular}
\par\smallskip
\begin{minipage}{\linewidth}
\footnotesize\raggedright
Note: A check mark indicates inclusion, and a dash indicates omission.
\end{minipage}
\end{table}

The full augmentation configuration achieves an SR@8 of 70.33\%. Removing \emph{dark}, \emph{micro}, or both reduces SR@8 by 9.50, 7.00, and 17.50 percentage points, respectively.
Combining the augmentations yields the highest mean number of correct matches.
One possible explanation is that \emph{dark} varies brightness and contrast, while \emph{micro} simulates vignetting and noise in microscopy tiles.
Together, the two augmentations train the model to adapt to noise and to illumination differences resembling those in microscopy.

\subsubsection{Number of Unfrozen Transformer Layers}

\begin{figure}[htbp]
\centering
\begin{minipage}[t]{0.325\linewidth}
\centering
\includegraphics[width=\linewidth]{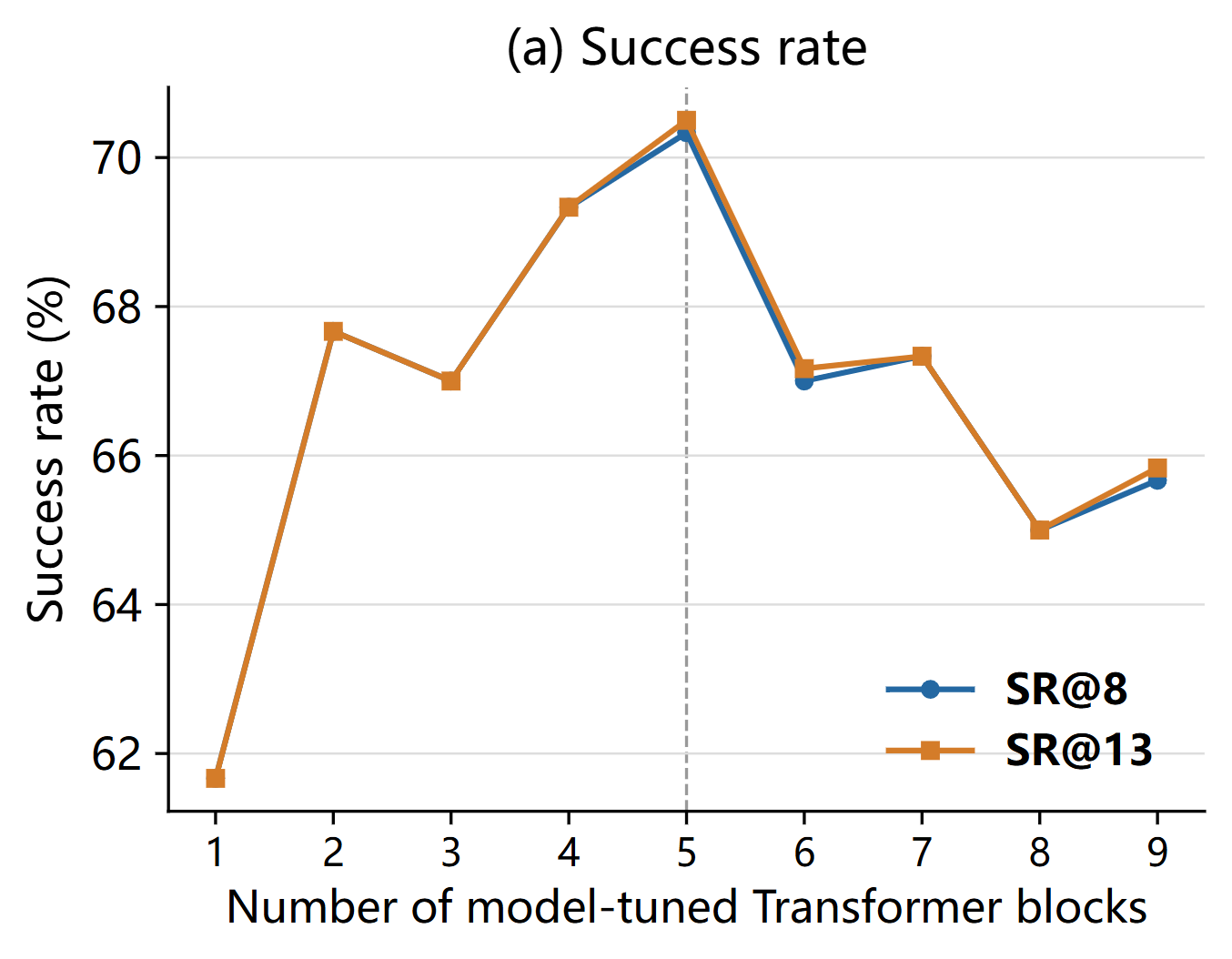}
\end{minipage}\hfill
\begin{minipage}[t]{0.325\linewidth}
\centering
\includegraphics[width=\linewidth]{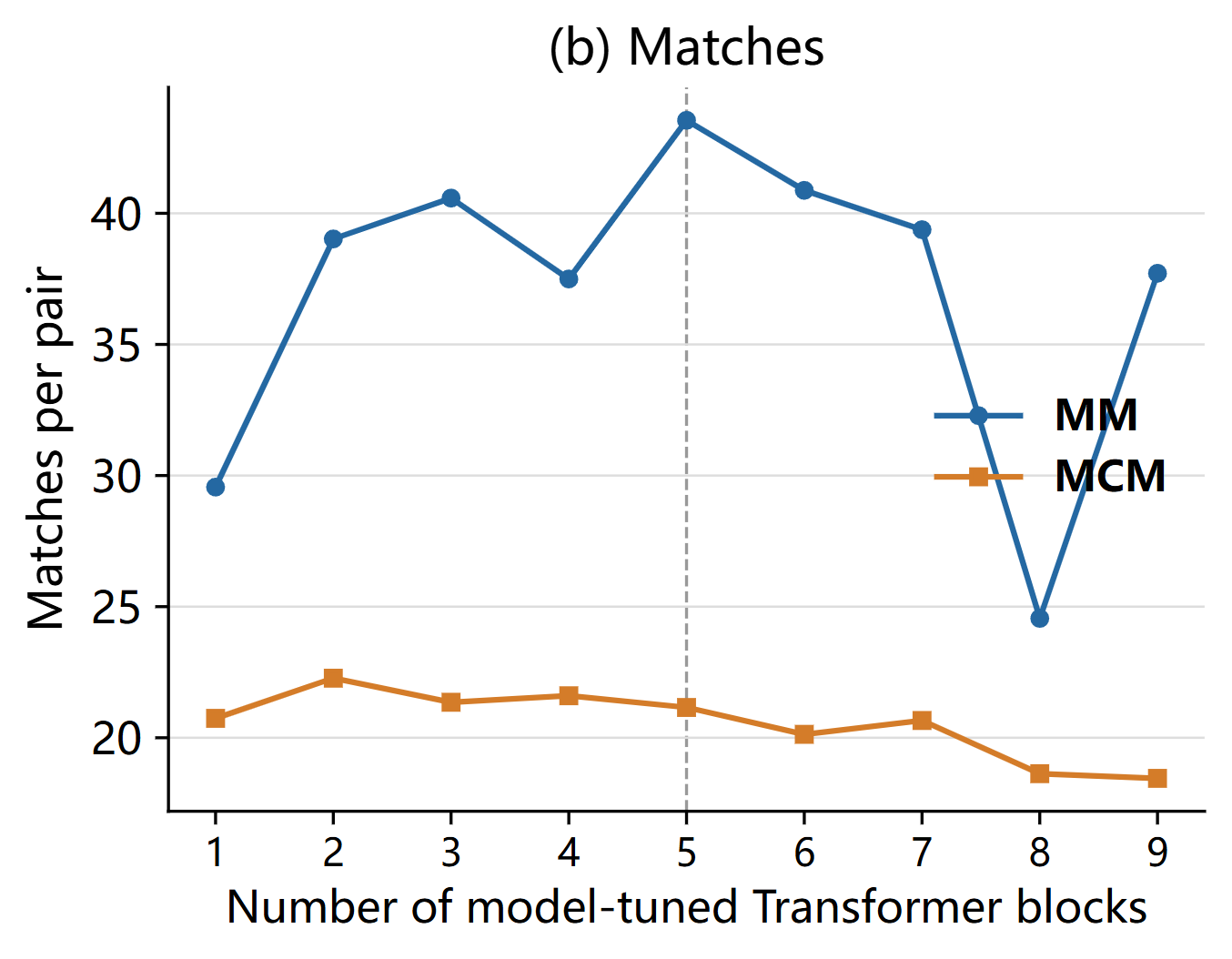}
\end{minipage}\hfill
\begin{minipage}[t]{0.325\linewidth}
\centering
\includegraphics[width=\linewidth]{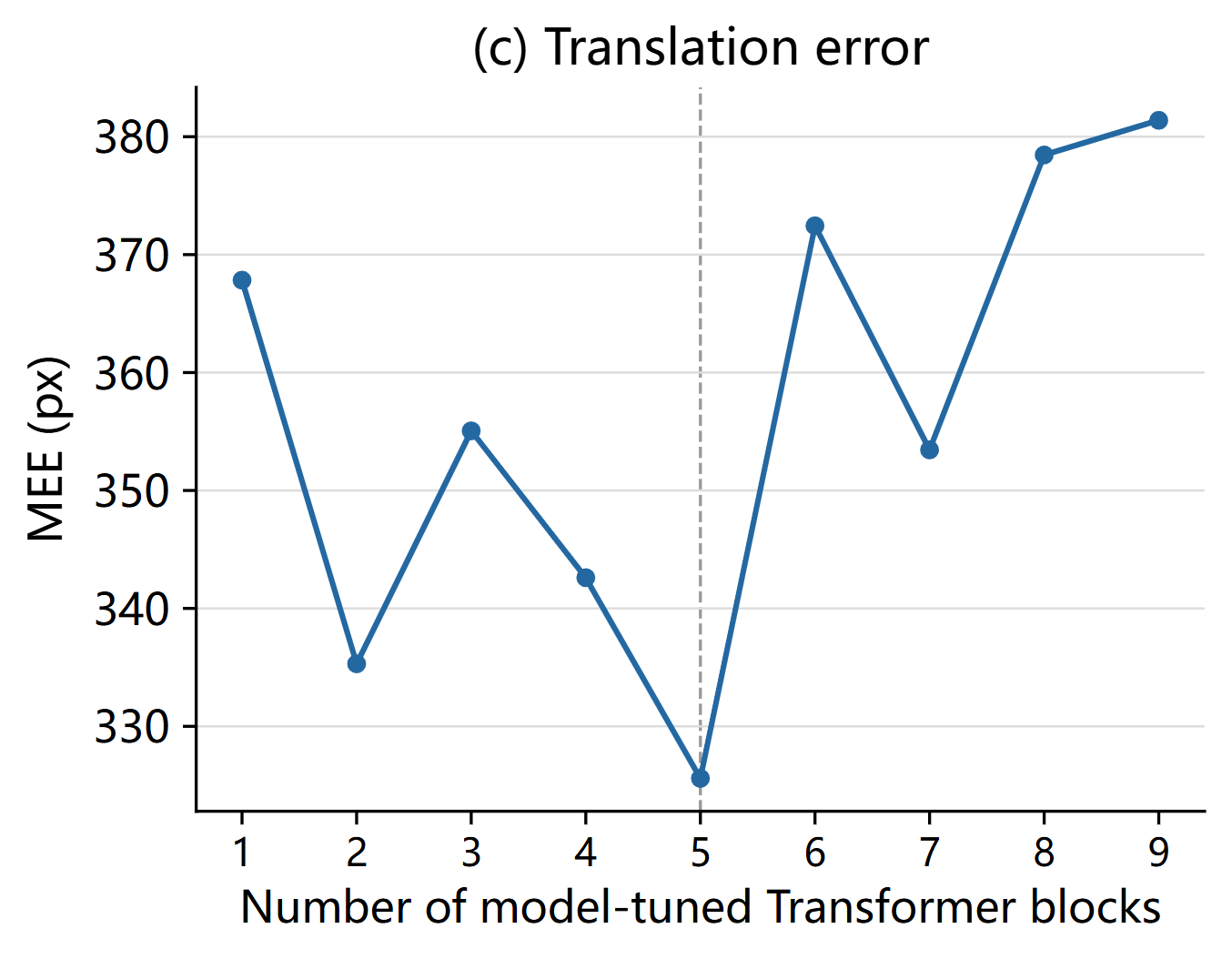}
\end{minipage}
\caption{Matching and translation estimation results for different numbers of unfrozen Transformer layers}
\label{fig:transformer-ablation}
\begin{minipage}{\linewidth}
\footnotesize\raggedright
Note: The horizontal axis shows the number of consecutive Transformer layers unfrozen from the first layer. The dashed line marks the selected configuration with the first five layers unfrozen.
\end{minipage}
\end{figure}

To assess how the range of fine-tuned matcher parameters affects the full model, we test configurations that unfreeze the first one through the first nine LightGlue Transformer layers while keeping the remaining layers frozen.
Fig.~\ref{fig:transformer-ablation} shows the success rates within tolerance, match counts, and translation errors for the different numbers of unfrozen layers.

Unfreezing only the first layer yields an SR@8 of 61.67\%.
Unfreezing the first five layers yields an SR@8 of 70.33\% and an SR@13 of 70.50\%, the highest values among the configurations tested.
Unfreezing additional layers generally lowers the success rates, though the rates fluctuate.
One possible explanation is that unfreezing fewer layers limits the number of parameters available to adapt the matcher to microscopy textures.
With more layers unfrozen, the matcher may be more prone to overfitting under the current training settings, which may reduce test performance.
Unfreezing the first five layers offers a good balance.

\subsubsection{Training Data Sources}

To assess the effect of the training image sources, we construct training sets using only COCO images, only materials micrographs, or both sources and compare these settings under identical conditions. Table~\ref{tab:training-data-ablation} presents the results.

\begin{table}[htbp]
\centering
\caption{Results of the training data source ablation}
\label{tab:training-data-ablation}
\small
\setlength{\tabcolsep}{3pt}
\renewcommand{\arraystretch}{1.15}
\begin{tabular}{@{}ccrrrrrr@{}}
\toprule
COCO & \shortstack{Material\\images} & \shortstack{SR@8\\(\%) $\uparrow$} & \shortstack{SR@13\\(\%) $\uparrow$} & MM $\uparrow$ & MCM $\uparrow$ & \shortstack{MEE (px)\\$\downarrow$} & \shortstack{Avg. Time\\(ms/pair) $\downarrow$} \\
\midrule
$\checkmark$ & -- & \underline{61.83} & 61.83 & \underline{38.03} & \underline{20.23} & \underline{405.48} & \textbf{141.54} \\
-- & $\checkmark$ & \underline{61.83} & \underline{62.00} & 33.98 & 18.36 & 429.93 & \underline{147.15} \\
$\checkmark$ & $\checkmark$ & \textbf{70.33} & \textbf{70.50} & \textbf{43.55} & \textbf{21.16} & \textbf{325.59} & 158.46 \\
\bottomrule
\end{tabular}
\par\smallskip
\begin{minipage}{\linewidth}
\footnotesize\raggedright
Note: A check mark indicates inclusion, and a dash indicates omission.
\end{minipage}
\end{table}

Training on COCO images alone or on materials micrographs alone yields the same SR@8 of 61.83\%.
Using both sources increases SR@8 by 8.50 percentage points relative to either single-source setting. The mean numbers of matches and correct matches reach 43.55 and 21.16, respectively, exceeding both single-source settings. MEE falls from 405.48~px and 429.93~px for the respective single-source settings to 325.59~px.
One possible explanation is that COCO images provide a wider variety of edges, contours, and textures, while materials micrographs provide microstructural textures closer to those in the test images.
Combining the two sources can expose the matcher to greater diversity in local structures and help it adapt to the target imaging conditions.

\section{Discussion}

Wide-field stitching extends the area covered by materials micrographs while preserving local detail. The resulting images support analysis of the spatial distribution of microstructural features and quantitative characterization.
Registration of neighboring tiles is fundamental to this workflow. Misalignment of a single pair can disrupt the continuity of microstructural features at the seam and propagate errors through the multi-tile layout.
Repetitive textures, weak textures, and photometric differences in materials micrographs can reduce the accuracy of conventional registration methods.

For microscopy image registration, MicroGlue combines SuperPoint feature extraction, a LightGlue matcher fine-tuned with supervision, and translation estimation by displacement binning.
We construct a dataset that accounts for the characteristics of materials micrographs described above and use it to fine-tune the LightGlue matcher with supervision.
On 600 pairs of real materials microscopy tiles, MicroGlue improves SR@8 and SR@13 by 31.17 and 31.33 percentage points, respectively, over the direct SuperPoint + LightGlue baseline. The mean number of correct matches increases from 13.94 to 21.16. These results indicate improved registration performance in the target setting.

The ablation studies show that combining the two photometric augmentations yields higher SR@8 than either alone, and that combining COCO images with materials micrographs yields higher SR@8 than either training source alone.
One possible explanation is that \emph{dark} broadens the range of photometric variations and degradations, while \emph{micro} introduces differences in vignetting and noise that better resemble those between microscopy tiles. COCO images provide diverse local structures, while materials micrographs provide microstructural textures closer to those in the target setting.
Unfreezing the first five Transformer layers yielded the highest success rate within tolerance in the ablation on the number of unfrozen layers.
Unfreezing fewer layers limits the number of parameters available to adapt the matcher to microscopy textures.
Unfreezing more layers may make the matcher more prone to overfitting the training samples under the current settings.

Although MicroGlue substantially improves the registration success rate over the direct baseline, 29.50\% of test pairs still fail to stitch within the 13~px tolerance.
One possible reason is that SuperPoint may detect too few distinctive interest points in weakly textured overlap regions, leaving the matcher with too few reliable correspondences to estimate translation.
In image pairs with extensive repetitive textures, structures at different locations may produce highly similar descriptors. Even after fine-tuning, the matcher may incorrectly associate points from distinct locations and thereby affect the displacement estimate.

The number and sources of the training and test images are limited, so they do not cover the full range of material microstructures and imaging characteristics encountered in practice.
Although training data generation combines COCO images and a variety of materials micrographs and uses multiple photometric augmentations, the model's applicability across all settings remains uncertain.
The approach provides a starting point for new materials or imaging conditions. Data can be generated from source images, augmentation parameters can be adjusted to reflect the imaging differences, and the model can be trained in the same way.

Future work can improve feature extraction and generalization across datasets.
To address weak and repetitive textures in materials micrographs, future work could adapt SuperPoint or design a feature extractor specifically for these images. Such changes could improve keypoint detection in weakly textured regions and make descriptors more discriminative in repetitive regions, providing more reliable features for matching.
As larger and more diverse collections of materials micrographs become available, they could be used to build datasets for evaluating generalization. The results could guide adjustments to the training data composition, augmentation strategy, and model parameters to improve MicroGlue's registration performance across materials microscopy settings.

\section{Conclusion}

We propose MicroGlue for translation registration of materials microscopy tiles. The method combines SuperPoint feature extraction, a LightGlue matcher, and displacement binning. We construct image pairs with ground-truth translations and apply photometric augmentations to fine-tune the LightGlue matcher with supervision, adapting it to the target setting.

On 600 independently acquired pairs of real materials microscopy tiles, MicroGlue improves SR@8 and SR@13 by 31.17 and 31.33 percentage points, respectively, over the SuperPoint + LightGlue baseline, and increases the mean number of correct matches from 13.94 to 21.16. Ablation studies show that combining the two photometric augmentations and combining the two sources of training images both improve the success rate within tolerance; unfreezing the first five Transformer layers performs best among the configurations compared.

These results show that fine-tuning a learning-based matcher for materials micrographs improves the translation registration of neighboring tiles and provides a viable approach for wide-field microscopy stitching.

\section*{Data availability}
The MicroGlue code, trained model weights, and test set are publicly available at \url{https://github.com/LittlePotatoW/microglue}.
Other data supporting the findings of this study are available from the corresponding author upon reasonable request.

\section*{CRediT authorship contribution statement}
\textbf{Zhiming Wu:} Conceptualization, Methodology, Investigation, Data curation, Formal analysis, Visualization, Writing -- original draft.
\textbf{Boyuan Ma:} Conceptualization, Supervision, Writing -- review \& editing, Project administration, Funding acquisition.

\section*{Acknowledgment}
This work was supported by the National Science and Technology Major Project under Grant 2024ZD0608200.

\section*{Declaration of generative AI and AI-assisted technologies in the manuscript preparation process}
During the preparation of this manuscript, the authors used OpenAI Codex to assist with translation and improve the clarity of the writing. After using this tool, the authors reviewed and edited the content as needed and take full responsibility for the content of the published article.

\bibliographystyle{elsarticle-num}
\bibliography{references}

\end{document}